\RequirePackage{amsmath}
\documentclass[dvipsnames,runningheads]{llncs}
\usepackage[T1]{fontenc}
\usepackage[misc]{ifsym}
\usepackage{lmodern}
\usepackage{graphicx}
\usepackage{commands}
\usepackage[hidelinks]{hyperref}
\usepackage{color}
\usepackage[export]{adjustbox}
\usepackage{twemojis}
\usepackage{booktabs}

\begin{document}
\title{\texttwemoji{pig face} Higher Order Gaussian Splatting \texttwemoji{pig face}}
%
%
\author{
Finn M. Sherry\textsuperscript{\Letter} \and
Bart M.N. Smets
}
\authorrunning{F.M. Sherry \& B.M.N. Smets}
%
\institute{
CASA \& EAISI, Dept. of Mathematics \& Computer Science, Eindhoven University of Technology, the Netherlands\\
\email{\{f.m.sherry, b.m.n.smets\}@tue.nl}
}
\maketitle

\begin{abstract}
Gaussian splatting is a technique initially developed to reconstruct 3D scenes from 2D views and to allow real-time rendering of these scenes.
Since its introduction in 2023, many extensions have been proposed.
Recently, splatting has been used to generate sparse representations of dense data by directly fitting on that data, removing the multi-view reconstruction aspect.
These representations can be used in manifold ways, including for compression and real-time rendering.
Another interesting application of splatting is as representations that are more geometrically interpretable than a dense grid.
The transformer architecture is a natural choice for processing splats, where splats can be treated as tokens.
Since the cost of the attention mechanism scales quadratically in the number of tokens, it makes sense to increase the complexity of individual splats so that the same reconstruction quality can be achieved with fewer splats.

Taking inspiration from Gaussian-Hermite moments and the Hermite transform, we introduce higher order Gaussian splatting (HOGS).
Gaussian splats are multiplied by stacks of Hermite polynomials, which can represent primitive shapes such as blobs, edges, and lines.
We test HOGS on a 2D and a 3D super-resolution task; the addition of the higher order polynomials improves the reconstruction quality at equal splat count.

\end{abstract}

\section{Introduction}\label{sec:introduction}
Gaussian splatting was introduced in 2023 as an alternative to Neural Radiance Fields \cite{Kerbl20233DRendering}, allowing for scene reconstruction from 2D views and real-time rendering.
Since then, there has been a lot of interest in improving the method.
For example, Diolatzis et al. \cite{Diolatzis2024NDFunctions} considers fitting N-dimensional Gaussians to high dimensional functions,
allowing e.g. for the inclusion of view direction and material properties to enhance reflection quality.
In \cite{Condor2026GaborFields}, Gabor kernels are used instead of plain Gaussians to create a level-of-detail hierarchy for volume rendering. 

One line of research sets aside the multi-view reconstruction aspect of Gaussian splatting, and instead focuses on using splats as a sparse representation for dense data such as volumes and images.
Such representations have various applications.
In \cite{Dyken2026ExplicitVolumes}, Gaussian splats are fitted directly on (not necessarily structured) volumes, to produce simple (mesh-free) and compressed representations to sample from.
Gaussian splats can also be used to enable real-time rendering of medical volumes \cite{Kraft2026VolumetricSplatting}.
Splatting can also produce interpretable representations of data: Smets et al. \cite{Smets2026SymmetryTransformers} use 2D Gaussian splatting to obtain a geometric representation of images, from which the GLInT architecture can learn the symmetries of the dataset.

Transformer architectures naturally lend themselves to set data like Gaussian splats.
However, the attention mechanism scales quadratically in the number of splats.
Reducing the number of splats needed to fit data by increasing their complexity is therefore beneficial for downstream transformer-based tasks.

\begin{figure}
\centering
\includegraphics[width=\linewidth]{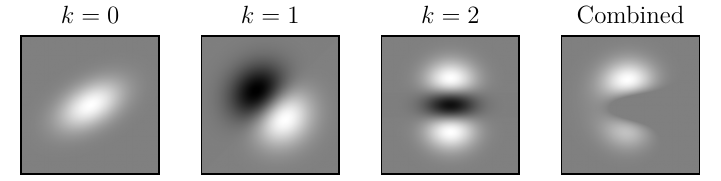}
\caption{Examples of Gaussian-Hermite functions, with Hermite functions of order \(k = 0, 1, 2\), representing blobs, edges, and lines.
By combining the three primitive shapes, more complex shapes can be formed.}\label{fig:Gaussian-Hermite}
\end{figure}

We take inspiration from the well-studied Gaussian-Hermite moments \cite{Yang2011ImageMoments} and the Hermite transform \cite{Martens1990HermiteTheory},
which expand images and volumes using products of Gaussians and Hermite polynomials.
Moment representations are useful for shape analysis \cite{Boutin2013PascalImage,Yang2011ImageMoments}.
Indeed, Fig.~\ref{fig:Gaussian-Hermite} shows that Gaussian-Hermite functions can be used to represent primitive features such as blobs, edges, and lines.
By stacking these, more complex shapes can be formed.
Gaussian-Hermite functions have previously been investigated for splatting. 
In 2DGH \cite{Yu20252DFeatures}, 2D Gaussian-Hermite functions are used to represent surfaces in 3D scenes.

\subsubsection{Contributions.}
We investigate higher order Gaussian splatting (HOGS).
Compared to 2DGH \cite{Yu20252DFeatures}, the dimension of our splats matches the dimension of the underlying data.
Additionally, the splats are fitted directly on the image or volume, instead of from 2D views of a 3D scene.
We release an implementation for fitting and voxelising HOGS on 2D and 3D data at \url{https://github.com/finnsherry/HOGS}, using PyTorch and Triton.
Our main interest is in producing sparse, geometrically interpretable representations of images and volumes.
We test HOGS on a 2D and 3D super-resolution task, and show that the performance at equal number of splats is improved by the inclusion of the higher order polynomials.
The gain is largest when the number of splats is low,  
Our formulation still allows for ray-integration in closed form,
so that HOGS can in principle be included in existing multi-view reconstruction methods such as \cite{Kerbl20233DRendering}; this is beyond the scope of the current article.
\section{Higher order Gaussian splatting}\label{sec:higher_order_gaussian_splatting}
We here explain how a HOGS splat is constructed, and how HOGS can be fitted on dense data.
We consider only grayscale data; the method can easily be extended to handle multi-channel data such as colour images.
A HOGS splat is defined as the product of a Gaussian and a stack of Hermite polynomials.

\subsubsection{Gaussians.} 
As in most Gaussian splatting literature (e.g. \cite{Kerbl20233DRendering,Yu20252DFeatures,Dyken2026ExplicitVolumes})
we work with unnormalised Gaussians of the form
\begin{equation}\label{eq:statistical_Gaussian}
G(\vec{x}) \coloneqq \exp\left(-\frac{(\vec{x} - \vec{\mu})^\top \mat{\Sigma}^{-1}(\vec{x} - \vec{\mu})}{2}\right),
\end{equation}
where \(\vec{\mu}\) is the centre and \(\mat{\Sigma}\) defines the elliptical shape of the Gaussian.
We take a different perspective, inspired by classical wavelet theory.
Specifically, we consider the mother Gaussian 
\begin{equation}\label{eq:mother_Gaussian}
\psi(\vec{x}) \coloneqq \exp\left(-\frac{\|\vec{x}\|^2}{2}\right);
\end{equation}
other Gaussians are formed by placing the mother Gaussian with an element \((\vec{y}, \mat{A})\) in the affine group \(\Aff^+(\R^d) \coloneqq \R^2 \rtimes \GL^+(\R^d)\):
\begin{equation}\label{eq:transformed_Gaussian}
((\vec{y}, \mat{A}) \psi)(\vec{x}) \coloneqq \psi((\vec{y}, \mat{A})^{-1} \vec{x}) = \exp\left(-\frac{\|\mat{A}^{-1} (\vec{x} - \vec{y})\|^2}{2}\right).
\end{equation}
We choose not to normalise by the determinant of \(\mat{A}\); the transformation therefore is not unitary.
The advantage of this is that the Gaussian can behave as a window, taking value 1 at its centre and 0 far from its centre.
This allows for shape and colour intensity to be disentangled more cleanly.

Any Gaussian of the form \eqref{eq:statistical_Gaussian} can be formed using \eqref{eq:transformed_Gaussian}:
choose \(\vec{y} = \vec{\mu}\) and \(\mat{A} = \sqrt{\mat{\Sigma}}\).\footnote{Here the square root can be taken as \(\mat{\Sigma}\) is assumed to be symmetric positive definite.}
This means that the space of Gaussians can be seen as a \(\Aff^+(\R^d)\)-homogeneous space.
We can therefore parametrise Gaussians using the affine group.
Note that \(\Stab_{\Aff^+(\R^d)} \psi = \SO(d)\), i.e.\ the mother Gaussian is invariant under rotations around the origin.
Hence, the Gaussians form a \emph{proper} homogeneous space, i.e.\ it is not diffeomorphic to the whole group \(\Aff^+(\R^d)\).
Later, we will see that the multiplication by Hermite polynomials can be used to break this symmetry.

\subsubsection{Hermite polynomials.}
In 1D, the \(n\)-th order Hermite polynomial is given by
\begin{equation}\label{eq:1D_hermite_polynomial}
\He_n(x) \coloneqq (-1)^n \exp\left(\frac{x^2}{2}\right) \frac{\diff^n}{\diff x^n} \exp\left(-\frac{x^2}{2}\right).
\end{equation}
For example, the Hermite polynomials of order 0, 1, and 2 are
\[
\He_0(x) = 1,\, \He_1(x) = x,\, \He_2(x) = x^2 - 1,
\]
respectively.
Hermite polynomials form a complete orthogonal basis for \(\mathbb{L}_2(\R, \psi)\):
\[
(\He_m, \He_n) = 0 \textrm{ for } m \neq n, \textrm{ and } \forall n \in \N, (\He_n, f) = 0 \implies f = 0.
\]
Higher dimensional Hermite polynomials are formed by taking the tensor product of 1D Hermite polynomials along orthogonal axes.
For example, we define the 2D Hermite polynomial \(\He_{m n}(x, y) \coloneqq \He_m(x) \He_n(y)\).
We define the order of a higher dimensional Hermite polynomials as the sum of the orders of its 1D components.

A \(d\)-dimensional stack of Hermite polynomials of order \(k \in \N\) is then given by \(\sum_{|\alpha| \leq k} c_\alpha \He_\alpha\), where \(\alpha \in \N^d\) is a multi-index, \(|\alpha| = \sum_{i = 1}^d \alpha_i\), and \(c_\alpha \in \R\).
For order \(k = 2\), such a stack can be written as
\begin{equation}\label{eq:hermite_stack}
p(\vec{x}; c, \vec{b}, \mat{H}) \coloneqq c + \vec{b}^\top \vec{x} + \vec{x}^\top \mat{H} \vec{x} - \tr \mat{H},
\end{equation}
where \(c \in \R\), \(\vec{b} \in \R^d\), and \(\mat{H} \in \R^{d \times d}\) symmetric.\footnote{Any antisymmetric part would make no contribution to \eqref{eq:hermite_stack}.}
We now parametrise our order 2 Hermite polynomials using \(c\), \(\vec{b}\), and \(\mat{H}\).
We collect these parameters in a flattened vector \(\vec{\theta} \coloneqq (c, \vec{b}, (\mat{H}_{ij})_{i \leq j}) \in \R^{1 + d + d (d + 1)/2}\) and write \(p(\vec{x}; \vec{\theta}) \coloneqq p(\vec{x}; c, \vec{b}, \mat{H})\).

\subsubsection{HOGS.}
To form HOGS, we take the product of a Gaussian with a stack of Hermite polynomials.
A single splat is specified using a group element \(g \in \Aff^+(\R^d)\) and polynomial coefficients.
For the sake of illustration, we consider the case in which the polynomial order \(k = 2\); other cases work analogously.

The mother HOGS is given by combining \eqref{eq:mother_Gaussian} and \eqref{eq:hermite_stack}:
\begin{equation}\label{eq:mother_HOGS}
\phi(\vec{x}; \vec{\theta}) \coloneqq \psi(\vec{x}) p(\vec{x}; \vec{\theta}) = \exp\left(-\frac{\|\vec{x}\|^2}{2}\right) (c + \vec{b}^\top \vec{x} + \vec{x}^\top \mat{H} \vec{x} - \tr \mat{H}).
\end{equation}
The splats are now also placed by transforming the mother HOGS using the affine group:
\begin{equation}\label{eq:transformed_HOGS}
g \phi(\vec{x}; \vec{\theta}) \coloneqq \phi(g^{-1} \vec{x}; \vec{\theta}) = \psi(g^{-1} \vec{x}) p(g^{-1} \vec{x}; \vec{\theta}).
\end{equation}
This means that the Hermite polynomials are effectively defined in the frame induced by \(g \in \Aff^+(\R^d)\).
\begin{remark}
The Hermite polynomials break the symmetries of the Gaussian: whereas the mother Gaussian \(\psi\) is invariant under rotations in \(\SO(d)\), the mother HOGS is generically\footnote{For non-zero \(\vec{b}\) and \(\mat{H}\) with distinct eigenvalues.} only invariant under the identity.
However, there is still redundancy in the parametrisation, since for \(\mat{R} \in \SO(d)\) we have
\[
(\vec{0}, \mat{R}) \phi(\vec{x}; c, \mat{R}^{-1} \vec{b}, \mat{R}^{-1} \mat{H} \mat{R}) = \phi(\vec{x}; c, \vec{b}, \mat{H}).
\]
\end{remark}
Fields of HOGS are made by taking linear combinations of some \(N \in \N\) splats:
\begin{equation}\label{eq:HOGS_field}
\Phi(\vec{x}; \{(g_i, \vec{\theta}_i)\}_{i = 1}^N) \coloneqq \sum_{i = 1}^N g_i \phi(\vec{x}; \vec{\theta}_i),
\end{equation}
where \(\{(g_i, \vec{\theta}_i)\}_{i = 1}^N\) is the (multi-)set of parameters per splat.

Such a field can be fitted on dense data \(f: \R^d \to \R\), using standard optimisation methods, such as Adam \cite{Kingma2015AdamOptimization}, on some loss function.
We clamp the field to be bigger than 0, compute the L2 loss, and add a slight penalisation for undershooting:
\begin{equation}\label{eq:l2_loss}
L(\{(g_i, \vec{\theta}_i)\}_{i = 1}^N) \coloneqq \frac{1}{|\Omega|} \int_\Omega |f(\vec{x}) - \Phi(\vec{x}; \{(g_i, \vec{\theta}_i)\}_{i = 1}^N)|^2 + \lambda \Phi(\vec{x}; \{(g_i, \vec{\theta}_i)\}_{i = 1}^N)_-^2 \diff \vec{x} 
\end{equation}
for \(\lambda > 0\), and with \(a_- \coloneqq \max\{0, -a\}\) for \(a \in \R\).
In other works, a structural similarity index measure (SSIM) \cite{Wang2004ImageSimilarity} loss is often added (e.g.\ \cite{Kerbl20233DRendering,Condor2026GaborFields});
this did not improve the fit in our experiments.

\section{Experiments}\label{sec:experiments}
We use HOGS for a 2D and 3D super-resolution task, with linear interpolation as a baseline.
We report the root mean square error (RMSE), peak signal-to-noise ratio (PSNR), and structural similarity index measure (SSIM) \cite{Wang2004ImageSimilarity}.
The implementation of HOGS and the experiments, which require a CUDA GPU, are available at \url{https://github.com/finnsherry/HOGS}.

\begin{figure}
\centering
\setlength{\tabcolsep}{4pt}
\begin{tabular}{ccc}
\includegraphics[width=0.31\linewidth]{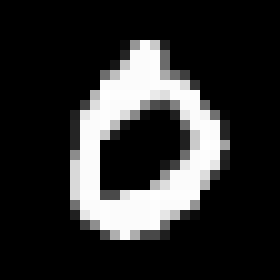} &
\includegraphics[width=0.31\linewidth]{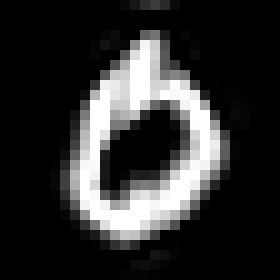} &
\includegraphics[width=0.31\linewidth]{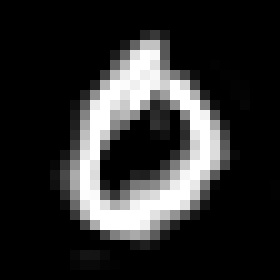} \\
(a) Fine & (b) \(k = 0\) & (c) \(k = 2\) \\
\includegraphics[width=0.31\linewidth]{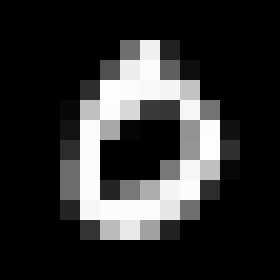} &
\includegraphics[width=0.31\linewidth]{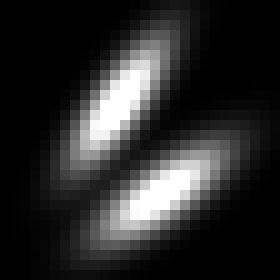} &
\includegraphics[width=0.31\linewidth]{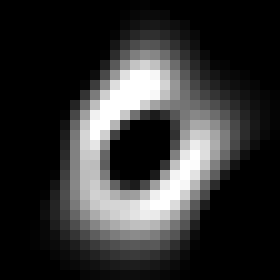} \\
(d) Coarse & (e) \(k = 0\) & (f) \(k = 2\)
\end{tabular}
\caption{Super-resolution of an MNIST 0 with \(N_S = 2\) (bottom row), 16 (top row) splats, using HOGS of order \(k = 0, 2\).}
\label{fig:2D_MNIST}
\end{figure}

\subsection{2D super-resolution: MNIST}\label{sec:experiments_2D}
We perform 2D super-resolution on the 10000 test images in the MNIST dataset of handwritten digits \cite{Bottou1994ComparisonRecognition}.\footnote{MNIST no longer seems to be available from \url{http://yann.lecun.com/exdb/mnist/}, but can now be found on mirrors such as \url{https://www.kaggle.com/datasets/hojjatk/mnist-dataset}.}
These experiments can be reproduced using the notebook \verb|2D_MNIST.ipynb| at \url{https://github.com/finnsherry/HOGS}.

The images have been normalised such that black and white correspond to 0 and 1.
We use the original images as ground truth, ``fine'' images, and downsample these by a factor 2 using a box filter to produce the ``coarse'' images.
We compare HOGS of order 0, which are simply normal Gaussian splats, to HOGS of order 2, with bilinear interpolation as a baseline.

The quantitative results can be found in Tab.~\ref{tab:2D_MNIST}. 
For every number of splats, the addition of higher orders improves the fit: RMSE decreases, and PSNR and SSIM increases.
With only 4 HOGS, and 44 parameters, a better reconstruction is found than using bilinear interpolation, which reconstructs directly from the 196 pixels in the coarse image.
As the number of splats increases, the relative benefit of the higher orders decreases.

We also show a qualitative comparison of normal Gaussian splats and HOGS in Fig.~\ref{fig:2D_MNIST}.
When the number of splats is high, the reconstruction is visually similar.
However, when there are just two splats, the added expressivity afforded by the polynomials means that the HOGS are able to reconstruct something that looks like a ``0'', whereas normal Gaussian splats cannot.

\begin{table}[t]
\centering
\setlength{\tabcolsep}{4pt}
\caption{Super-resolution results on MNIST (mean \(\pm\) standard deviation). \(N_S\) and \(N_P\) are the number of splats and parameters, respectively.}
\label{tab:2D_MNIST}
\begin{tabular}{c|cc| r@{\,\(\pm\)\,}l r@{\,\(\pm\)\,}l r@{\,\(\pm\)\,}l}
\toprule
Order & \(N_S\) & \(N_P\) & \multicolumn{2}{c}{RMSE $\downarrow$} & \multicolumn{2}{c}{PSNR (dB) $\uparrow$} & \multicolumn{2}{c}{SSIM $\uparrow$} \\
\midrule
0 & 2  & 12  & 0.190 & 0.055 & 14.86 & 3.02 & 0.519 & 0.197 \\
2 & 2  & 22  & 0.151 & 0.044 & 16.83 & 2.88 & 0.664 & 0.149 \\
\midrule
0 & 4  & 24  & 0.147 & 0.041 & 17.06 & 2.75 & 0.696 & 0.136 \\
2 & 4  & 44  & 0.106 & 0.027 & 19.79 & 2.31 & 0.838 & 0.068 \\
\midrule
0 & 8  & 48  & 0.109 & 0.029 & 19.56 & 2.45 & 0.843 & 0.068 \\
2 & 8  & 88  & 0.092 & 0.020 & 20.97 & 1.92 & 0.881 & 0.040 \\
\midrule
0 & 16 & 96  & 0.089 & 0.019 & 21.22 & 1.96 & 0.902 & 0.034 \\
2 & 16 & 176 & 0.086 & 0.017 & 21.52 & 1.76 & 0.886 & 0.038 \\
\midrule
Bilinear & -- & 196 & 0.120 & 0.016 & 18.50 & 1.22 & 0.763 & 0.039 \\
\bottomrule
\end{tabular}
\end{table}

\subsection{3D super-resolution: Pancreas-CT}\label{sec:experiments_3D}
We perform 3D super-resolution on the 80 volumes in the Pancreas-CT dataset \cite{Roth2016PancreasCT} of contrast enhanced 3D CT scans.
These experiments can be reproduced using the notebook \verb|3D_Pancreas-CT.ipynb| at \url{https://github.com/finnsherry/HOGS}.

The volumes show the entire torso, and come with segmentations of the pancreas, which we do not use in this experiment.
The metrics are computed within the mask of the body, as is standard in CT reconstruction \cite{SynthRAD2023,Kraft2026VolumetricSplatting};
they would otherwise be overly optimistic due to large amount of flat background which can be easily fitted.
The RMSE is given in the commonly used Hounsfield units (HU), an affine transform of the linear attenuation.
Note that the spread on the evaluation metrics is quite large, since some volumes are significantly harder to fit than others.
We use the original volumes as ground truth, ``fine'' volumes, and downsample these by a factor 2 using a box filter to produce the ``coarse'' volumes.
We compare HOGS of order 0, which are simply normal Gaussian splats, to HOGS of order 2, with trilinear interpolation as a baseline.

\begin{figure}
\centering
\setlength{\tabcolsep}{4pt}
\begin{tabular}{cccc}
\includegraphics[width=0.31\linewidth]{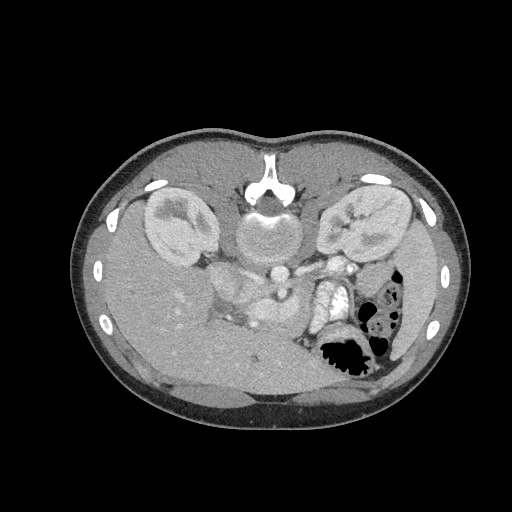} &
\includegraphics[width=0.31\linewidth]{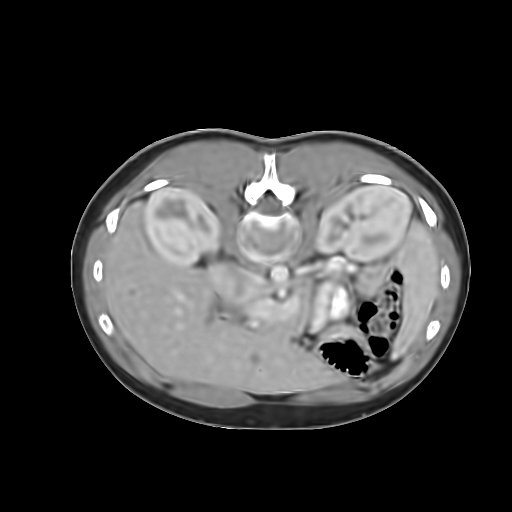} &
\includegraphics[width=0.31\linewidth]{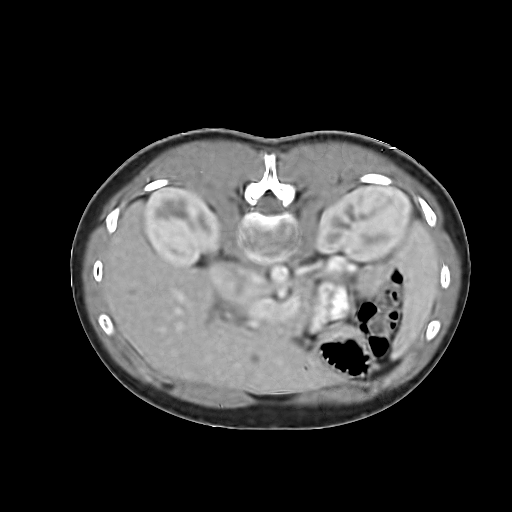} \\
(a) Fine & (b) \(k = 0\) & (c) \(k = 2\) \\
\includegraphics[width=0.31\linewidth]{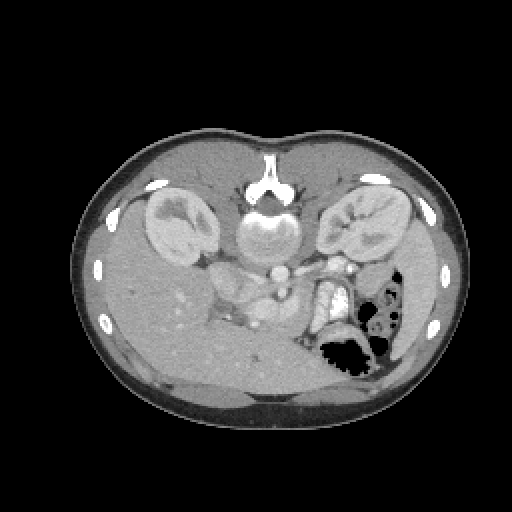} &
\includegraphics[width=0.31\linewidth]{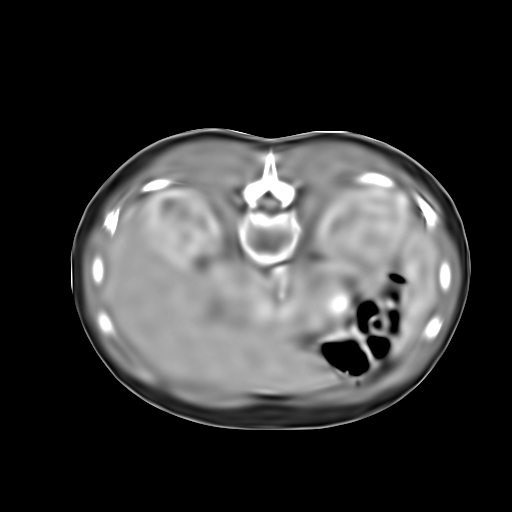} &
\includegraphics[width=0.31\linewidth]{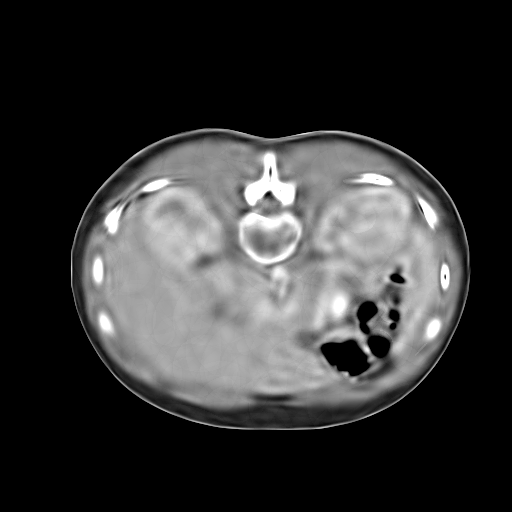} \\
(d) Coarse & (e) \(k = 0\) & (f) \(k = 2\)
\end{tabular}
\caption{Slice from a volume of Pancreas-CT on which super-resolution has been performed with \(N_S = 2500\) (bottom row), 20000 (top row) splats, using HOGS of order \(k = 0, 2\).}
\label{fig:3D_Pancreas-CT}
\end{figure}

The quantitative results can be found in Tab.~\ref{tab:3D_Pancreas-CT}. 
As in the 2D case, higher orders improves the fit at every considered number of splats.
The advantage over linear interpolation is even greater: with only 10000 splats, both normal Gaussian splats and HOGS produce a better fit than trilinear interpolation, which uses almost two orders of magnitude more data.
Once again, the relative benefit of the higher orders decreases with the total number of splats.

We also show a qualitative comparison of normal Gaussian splats and HOGS in Fig.~\ref{fig:3D_Pancreas-CT}.
Differences are most clear in the bottom right corner of the torso, where there are black ``holes'' in the attenuation.
The HOGS more faithfully capture the boundaries of these ``holes'', while the Gaussian splats merge the ``holes'' more quickly.

\begin{table}[t]
\centering
\setlength{\tabcolsep}{4pt}
\caption{Super-resolution results on Pancreas-CT (mean \(\pm\) standard deviation). \(N_S\) and \(N_P\) are the number of splats and parameters, respectively.}
\label{tab:3D_Pancreas-CT}
\begin{tabular}{c|cc| r@{\,\(\pm\)\,}l r@{\,\(\pm\)\,}l r@{\,\(\pm\)\,}l}
\toprule
Order & \(N_S / 10^3\) & \(N_P / 10^3\) & \multicolumn{2}{c}{RMSE (HU) $\downarrow$} & \multicolumn{2}{c}{PSNR (dB) $\uparrow$} & \multicolumn{2}{c}{SSIM $\uparrow$} \\
\midrule
0 & 2.5 & 25   & 66.500 & 5.686 & 31.83 & 1.72 & 0.858 & 0.031 \\
2 & 2.5 & 47.5 & 61.170 & 5.001 & 32.56 & 1.69 & 0.867 & 0.030 \\
\midrule
0 & 5   & 50   & 53.915 & 4.598 & 33.66 & 1.71 & 0.887 & 0.027 \\
2 & 5   & 95   & 49.990 & 4.158 & 34.31 & 1.70 & 0.893 & 0.027 \\
\midrule
0 & 10  & 100  & 44.180 & 3.968 & 35.39 & 1.74 & 0.911 & 0.025 \\
2 & 10  & 190  & 41.416 & 3.659 & 35.95 & 1.74 & 0.915 & 0.024 \\
\midrule
0 & 20  & 200  & 37.354 & 3.705 & 36.86 & 1.78 & 0.929 & 0.022 \\
2 & 20  & 380  & 35.936 & 3.703 & 37.20 & 1.80 & 0.932 & 0.022 \\
\midrule
Trilinear & -- & 7740\(^*\) & 45.819 & 4.776 & 35.09 & 1.76 & 0.943 & 0.018 \\
\bottomrule
\end{tabular}

\smallskip
{\footnotesize \(^*\)Average, since the volumes do not have uniform size.}
\end{table}

\subsubsection{Conclusion \& future work.}
We introduced higher order Gaussian splatting (HOGS).
We replace normal Gaussian splats by the product of Gaussians with stacks of Hermite polynomials.
Such products can represent geometric features such as blobs, edges, and lines. 
As a showcase, we apply HOGS to two super-resolution tasks: upscaling 2D MNIST digits \cite{Bottou1994ComparisonRecognition} and 3D attenuation volumes from the Pancreas-CT dataset \cite{Roth2016PancreasCT}.
The addition of the higher orders improves the quality of the fit.
When few splats are used, we see that HOGS can represent more complicated shapes.

In future work, we aim to further increase the expressivity of individual splats.
We also intend to use HOGS as a sparse, geometric representation for in a transformer architecture. 

\subsubsection{Acknowledgements.}
EAISI is gratefully acknowledged for financial support through the \href{https://www.tue.nl/en/research/institutes/eindhoven-artificial-intelligence-systems-institute/ai-research/eaisi-emdair-program/#c392690}{EMDAIR programme}.
We furthermore gratefully acknowledge the European Union for its financial support through HORIZON-MSCA-2020-SE project \href{https://doi.org/10.3030/101131557}{REMODEL}.
We thank Victor Klomp for his graduation project \cite{Klomp2025SparseSplatting}, during which 2D HOGS was initially explored.

\bibliographystyle{splncs04}
\bibliography{references}
\end{document}